# End-to-End Condition Monitoring of a VFD-Driven Induction Motor Using Commercial IO-Link Vibration Sensors and a 1D Convolutional Neural Network

Marisol Gil
*Industrial Engineering Department*
*University of Sonora*
Hermosillo, Mexico
a215202451@unison.mx

Fernando A Suarez
*Industrial Engineering Department*
*University of Sonora*
Hermosillo, Mexico
a225230059@unison.mx

Ramiro Valenzuela
*Industrial Engineering Department*
*University of Sonora*
Hermosillo, Mexico
a225230057@unison.mx

Jesus Pacheco
*Industrial Engineering Department*
*University of Sonora*
Hermosillo, Mexico
jesus.pacheco@unison.mx

Victor H. Benitez
*Industrial Engineering Department*
*University of Sonora*
Hermosillo, Mexico
victor.benitez@unison.mx

## Abstract

Automated monitoring of variable-frequency-drive (VFD) induction motors requires moving beyond static alarm thresholds and offline laboratory benchmarks. This paper builds and stress-tests an end-to-end operating-regime monitoring pipeline on commercial industrial hardware: an unloaded three-phase induction motor (Baldor-Reliance IDNM3538) instrumented with two IO-Link triaxial vibration sensors (Balluff BCM R15E and BCM R16E) connected to a Balluff Condition Monitoring Toolkit (CMTK) gateway. The sensors compute and stream Root Mean Square (RMS) vibration acceleration along three orthogonal axes at 1 Hz over REST and MQTT. Using chronologically held-out test segments across 15 drive speeds (V1–V15, 5–50 Hz), a supervised one-dimensional Convolutional Neural Network (1D-CNN, 12,591 parameters) trained on 4-sample sliding windows achieves 95.3% held-out test accuracy (weighted F1 = 0.951) and 95.3% ± 0.9% (population SD) across 5-fold cross-validation on training windows. Deployed on a Raspberry Pi 5 edge computer for 1 Hz stream replay, the model executes inference in 6.61 ms on average (11.73 ms maximum), and a 3-second setpoint-disagreement persistence rule suppresses isolated single-window errors, leaving 5 steady-state false alerts—three of which stem directly from the 49/50 Hz (V14/V15) overlap. To evaluate robustness beyond replayed same-session streams, we conduct live MQTT streaming experiments on a host laptop. Same-day live tests retain 91.25% accuracy on a two-band 8-speed subset (with errors remaining within each speed band, including V15 classified as V13) and 80.8% across 3 closely spaced low speeds. In contrast, cross-day random-order live validation across all 16 states (V0–V15) drops from 90.3% offline to 53.0% steady-state online (true macro F1 = 0.475), exhibiting a general upward class shift across mid-range speeds (V4–V8) and collapse onto V13 across upper speeds (V9–V15) alongside a >30% cross-day X-axis RMS shift on both sensors. These findings confirm the real-time edge feasibility of 1 Hz IO-Link vibration telemetry while demonstrating that single-session splits severely overestimate cross-day stability and highlighting the need for multi-day data collection, rigid mechanical mounting, and seeded-fault validation before shop-floor deployment.

## 1. Introduction

Three-phase induction motors drive pumps, fans, conveyors, and compressors across virtually every industrial sector [1]. Electric motor systems account for more than half of global electricity consumption and over 70% of industrial electrical demand [2]. When a critical motor stops unexpectedly, the dependent production line halts, generating severe financial losses—estimated at US$1.4 trillion annually among the world's 500 largest companies [3]. For decades, industrial assets were maintained on fixed calendar schedules, an approach that either replaces components

with substantial remaining useful life or fails to intercept faults developing between inspections. Condition-based maintenance (CBM) shifts maintenance decisions from static schedules to the actual physical state of the machine: equipment is monitored continuously and interventions are triggered only when measurable deviations emerge [4]. Anticipating incipient degradation reduces unplanned downtime and maintenance expenditure, forming a cornerstone of Industry 4.0 [5].

Vibration is the primary physical variable for monitoring rotating machinery because mechanical defects—such as rotor unbalance, shaft misalignment, mechanical looseness, and bearing wear—alter the vibration signature well before catastrophic failure [1], [6], [7]. Bearing failures alone represent 30% to 50% of all electric motor breakdowns [7]. In commercial condition monitoring systems, however, each incoming sensor reading is typically compared against a static alarm threshold. While static limits catch severe faults, they are poorly suited to motors driven by variable frequency drives (VFDs): vibration amplitude naturally changes with rotational speed, causing static thresholds to miss gradual degradation at low speeds or trigger false alarms whenever the operating speed changes [8]. Machine learning classifiers can model speed-dependent signatures, yet most published deep learning studies rely on labeled fault samples from laboratory test rigs and offline evaluations that rarely account for temporal data leakage or real-world industrial fieldbuses [9]–[11].

Industrial hardware capable of bridging this gap is already commercially available. Smart IO-Link sensors compute vibration indicators on board with built-in diagnostics [12], lightweight publish-subscribe protocols such as Message Queuing Telemetry Transport (MQTT) transport compact payloads across plant networks independently of existing PLC control logic [13], [14], and compact edge computers can execute trained neural networks locally without streaming raw data to the cloud [15]. Nevertheless, prior studies typically examine these components in isolation—training anomaly detectors on single faults [8], requiring labeled faults from external machines [16], or stopping at dashboard visualization that still depends on human inspection [17].

The objective of this work is not to propose a new neural network architecture or to claim fault diagnosis without fault data, but to build, document, and rigorously stress-test a complete, repeatable operating-regime monitoring chain for a VFD-driven induction motor using off-the-shelf industrial hardware. Specifically, we train supervised 1D-CNN speed-regime classifiers on healthy baseline vibration and raise an alert when the predicted regime persistently disagrees with the known VFD console setpoint. Our primary contributions are fourfold: (i) an end-to-end monitoring pipeline linking dual Balluff BCM IO-Link vibration sensors and a Balluff Condition Monitoring Toolkit (CMTK) gateway to a compact 1D-CNN (12,591 parameters) deployed on a Raspberry Pi 5 edge node; (ii) a 15-speed (V1–V15, 5–50 Hz) offline benchmark with chronologically held-out test segments and per-class diagnostics; (iii) real-time edge latency benchmarking (6.61 ms mean inference on the primary model) paired with a 3-second persistence alerting rule; and (iv) an empirical comparison across replayed streams, same-day live MQTT streaming, and cross-day random-order live validation that exposes how cross-day sensor distribution shifts (>30% X-axis RMS change) degrade single-session models on the shop floor.

The remainder of this paper is organized as follows. Section 2 reviews the technical background, related work, and system requirements. Section 3 details the physical testbed, offline training pipeline, online edge deployment, and live MQTT validation protocols. Section 4 reports the experimental results across offline, edge-replay, same-day live, and cross-day live modes. Section 5 discusses methodological limitations, physical drift hypotheses, and the distinction between speed classification and true fault detection, and Section 6 concludes with directions for future work.

## 2. Background and Related Work

### 2.1 Healthy-Baseline Monitoring vs. Supervised Regime Classification

Jardine et al. [4] structured condition-based maintenance into three sequential stages: data acquisition, data processing, and maintenance decision-making, distinguishing diagnostics (detecting existing faults) from prognostics (predicting future failure). Zonta et al. [5] further emphasized that Industry 4.0 predictive maintenance increasingly relies on data-driven artificial intelligence. Most supervised fault classifiers require labeled examples of every fault mode. On a real factory floor, however, production motors rarely fail, and intentionally damaging operational equipment to collect training data is impractical [9], [10]. One alternative is unsupervised anomaly detection trained solely on healthy data: Sakurada and Yairi [18] used autoencoders to detect subtle telemetry anomalies missed by Principal Component Analysis (PCA); Givnan et al. [8] applied stacked autoencoders to healthy industrial motor data (0.875 true positive rate, 0.92 precision on a single fault); Kiranyaz et al. [16] leveraged blind domain transition to transfer fault knowledge to a target motor with only healthy recordings (89%–95% recall); and Pacheco et al. [19] compared wavelet coefficients against a normal-operation reference model with $\pm 3\sigma$ control limits on an embedded microcontroller.

A complementary prerequisite for variable-speed machinery is verifying whether commercial sensor telemetry carries sufficient discriminative structure to track the motor's normal operating regimes across all VFD speeds. In the present study, we implement a supervised multi-class speed-regime classifier and evaluate setpoint-disagreement alerting as a stepping stone toward condition monitoring; because a closed-set classifier maps every input to one of the trained speed classes, explicit fault detection requires adding out-of-distribution scoring or seeded-fault validation, as discussed in Section 5.

## 2.2 1D-CNNs on Vibration Signals and RMS Indicators

Traditional vibration diagnostics rely on hand-crafted time- and frequency-domain features—such as Root Mean Square (RMS), kurtosis, crest factor, and Fast Fourier Transform (FFT) spectral peaks [6]. Under variable-speed VFD operation, however, stationarity assumptions break down and spectral resolution degrades. One-dimensional Convolutional Neural Networks (1D-CNNs) learn hierarchical temporal representations directly from sequential sensor streams without manual feature engineering [20]. In standard deep learning implementations, each 1D convolutional layer computes discrete cross-correlation of an input sequence $x[t]$ with a trainable kernel $w$ of length $K$, adds a bias $b$, and applies a nonlinear activation function $\sigma(\cdot)$:

$$s[t] = \sigma\left(b + \sum_{k=0}^{K-1} x[t+k]\, w[k]\right) \tag{1}$$

Ince et al. [21] applied a compact 1D-CNN to motor current for real-time fault detection with over 97% accuracy. Zhang et al. [22] demonstrated that a wide-first-kernel 1D-CNN maintained 90.0% accuracy across varying motor loads compared to ~80% for hand-crafted feature networks. Chuya-Sumba et al. [23] reached 99.64% accuracy on public bearing benchmarks with ~8 ms processing time per signal, while Shao and Kim [24] incorporated correlation alignment (CORAL) for unsupervised domain adaptation across load shifts. Broader surveys by Lei et al. [25] and Zhao et al. [26] confirm that deep temporal models consistently outperform manual feature pipelines.

A critical distinction in commercial industrial deployments is that smart IO-Link sensors rarely transmit high-rate raw waveforms continuously over fieldbuses. Instead, they process vibration internally and output compact 1 Hz condition indicators such as triaxial RMS acceleration. Because ISO 20816-1 evaluation zones are defined in vibration velocity [27] and ISO 20816-3 applies specifically to machines rated above 15 kW [28], fixed severity tables cannot be directly applied to sub-kilowatt VFD motors. Feeding multivariate RMS sequences into a 1D-CNN enables the model to learn inter-axis and temporal energy relationships specific to each operating speed—while acknowledging that incipient high-frequency bearing impacts that leave broadband RMS unchanged may require complementary waveform or spectral indicators.

## 2.3 Temporal Data Leakage, Splits, and Online Metrics

Evaluation protocol strongly impacts reported diagnostic accuracy. When overlapping sliding windows from a continuous recording are randomly shuffled across training and test sets, nearly identical adjacent samples appear in both partitions, measuring memorization rather than generalization. Smith and Randall [11] documented labeling ambiguities and rig artifacts in the widely used Case Western Reserve University (CWRU) dataset, and Hendriks et al. [10] showed substantial accuracy drops when training and test bearings were strictly separated. Jung et al. [9] further highlighted the necessity of recording across multiple speeds and loads. Beyond offline accuracy, multi-regime monitoring requires per-class precision, recall, and F1-score [29], while real-time deployment must be quantified by inference latency, detection delay after state transitions, and steady-state false alert rate [30].

### 2.4 IO-Link Sensors, Edge Computing, and MQTT Telemetry

IO-Link (IEC 61131-9) is a standardized point-to-point digital communication interface linking field sensors to an IO-Link master over standard unshielded three-wire cables, transmitting cyclic process data alongside device diagnostics [12]. Within the Industrial Internet of Things (IIoT) [13], edge gateways such as the Balluff CMTK aggregate IO-Link channels and expose telemetry via REST, OPC UA, and MQTT [14], [17] without altering existing PLC control logic. Halenar et al. [15] showed that executing analytics on edge hardware near the machine minimizes network overhead and transmits only actionable maintenance alerts.

### 2.5 Research Gap and System Requirements

Existing literature addresses pieces of the monitoring problem separately: laboratory 1D-CNNs evaluated offline on public benchmarks [22], [23], single-fault healthy-baseline detectors [8], or industrial IO-Link setups limited to manual visualization [17]. Few works document and stress-test the complete industrial chain—from commercial IO-Link vibration sensors through edge 1D-CNN inference and persistence alerting to cross-day live MQTT validation. To address this gap, our methodology satisfies three requirements:

1. Normal-operation telemetry is captured directly from commercial IO-Link sensors in their native 1 Hz RMS acceleration format without altering motor control wiring.
2. Data are recorded across all 15 discrete VFD operating speeds (V1–V15) to capture speed-dependent vibration signatures.
3. Final held-out test partitions are separated chronologically before windowing, per-class metrics and Raspberry Pi 5 inference latency are measured, and real-world robustness is stress-tested under both same-day and cross-day live MQTT streaming.

## 3. Methodology

The proposed monitoring methodology follows the two-stage architecture illustrated in Figure 1. The physical layer—comprising the VFD-driven induction motor, dual IO-Link vibration sensors, Balluff CMTK gateway, and laptop Python logger—generates continuous 1 Hz triaxial RMS acceleration readings. In the offline stage, chronologically partitioned steady-state runs are segmented into sliding windows to train and validate a compact 1D-CNN. In the online stage, the trained model executes on a Raspberry Pi 5 edge computer (for 1 Hz stream replay) or on the host laptop (for live MQTT streaming), receiving one reading per second via a circular ring buffer, outputting a speed-regime classification, and applying a persistence rule to raise alerts when the predicted regime deviates from the VFD console setpoint.

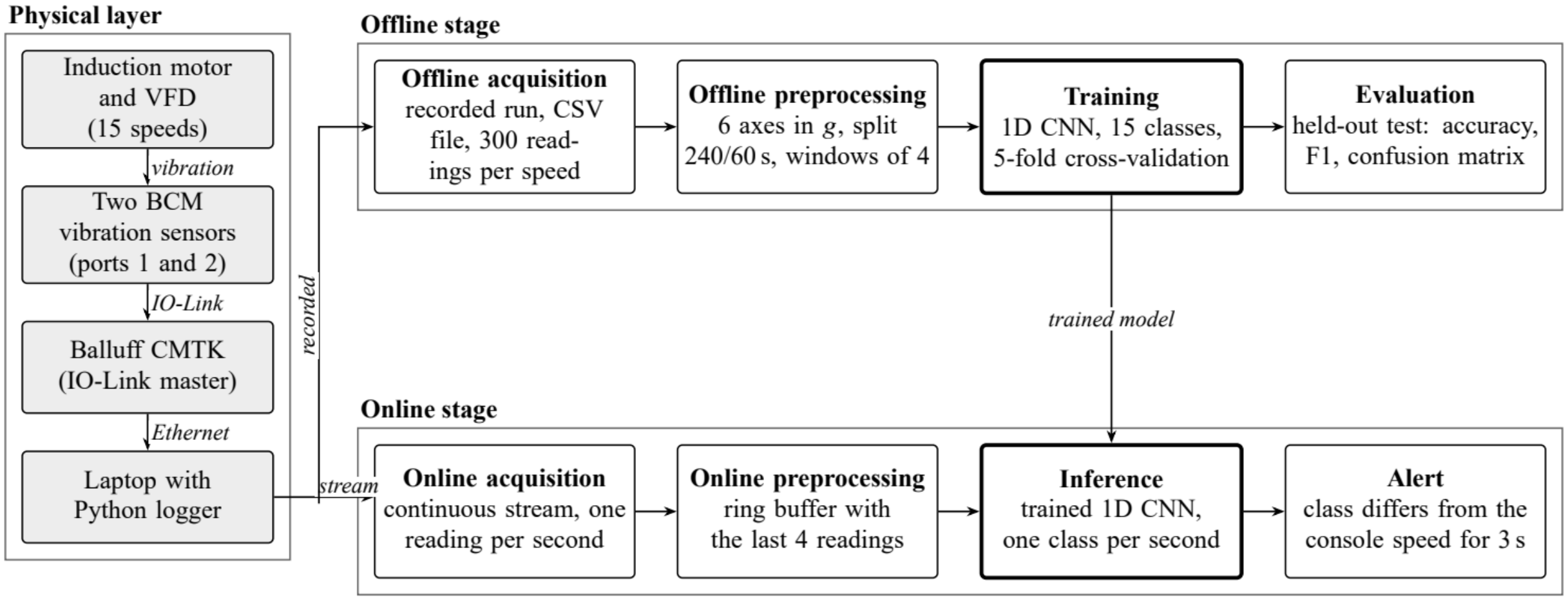

**Figure 1:** Proposed end-to-end monitoring framework spanning the physical layer (laptop data logger), offline model development stage, and online inference and alerting stage (deployed on a Raspberry Pi 5 for 1 Hz replay benchmarking and on the host laptop for live MQTT tests).

## 3.1 Physical Layer and Experimental Testbed

All experiments were conducted at the Industrial Engineering Department of the University of Sonora using an unloaded Baldor-Reliance IDNM3538 three-phase induction motor (0.5 hp, 4 poles, NEMA 56C frame) driven by a Baldor VS1SP21-1B VFD. Operating speeds were selected via binary switches on a control console wired to the VFD digital inputs: DI1 started the motor, DI2 selected clockwise rotation, and the four-bit input bank DI4–DI7 provided 16 binary codes (0–15), of which codes 0–14 encoded the 15 preset operating speeds V1–V15 (5–50 Hz, Table 1) and code 15 was unused (V0 denotes the motor-off state in the 16-state campaign). The motor's synchronous shaft speed (in rpm) relates to drive frequency f (in Hz) and pole count p as:

$$n_s = \frac{120f}{p} \tag{2}$$

For this 4-pole motor ($p = 4$), synchronous speed equals 30f rpm (shaft rotational frequency ≈ 0.5f Hz, spanning 150 rpm at 5 Hz to 1,500 rpm at 50 Hz).

**Table 1:** Preset operating speeds of the VFD control console and corresponding electrical drive frequencies f (Hz).

| Speed | V1 | V2 | V3 | V4 | V5 | V6 | V7 | V8 | V9 | V10 | V11 | V12 | V13 | V14 | V15 |
|---|---|---|---|---|---|---|---|---|---|---|---|---|---|---|---|
| f (Hz) | 5 | 8 | 11 | 14 | 17 | 20 | 23 | 26 | 29 | 33 | 36 | 40 | 45 | 49 | 50 |

Two commercial Balluff BCM triaxial vibration sensors—a BCM R15E (order code BCM0001) on port 1 and a BCM R16E (order code BCM0003) on port 2—were mounted directly on the cylindrical motor housing and connected via IO-Link to a Balluff CMTK edge gateway (BNI EGW-720-007-K095, static IP 192.168.10.1), as shown in Figure 2. Each sensor internally samples MEMS vibration and computes the RMS acceleration over one-second intervals along the X, Y, and Z axes:

$$a_{\mathrm{RMS}} = \sqrt{\frac{1}{N}\sum_{i=1}^{N} a^2[i]} \tag{3}$$

where $a[i]$ is the i-th acceleration sample within the 1 s window and $N$ is the number of internal samples. Each sensor transmits triaxial RMS values and the vector resultant as 32-bit floating-point process data in units of g over IO-Link at 1 Hz, which the CMTK exposes via its REST API and built-in MQTT broker (port 1883).

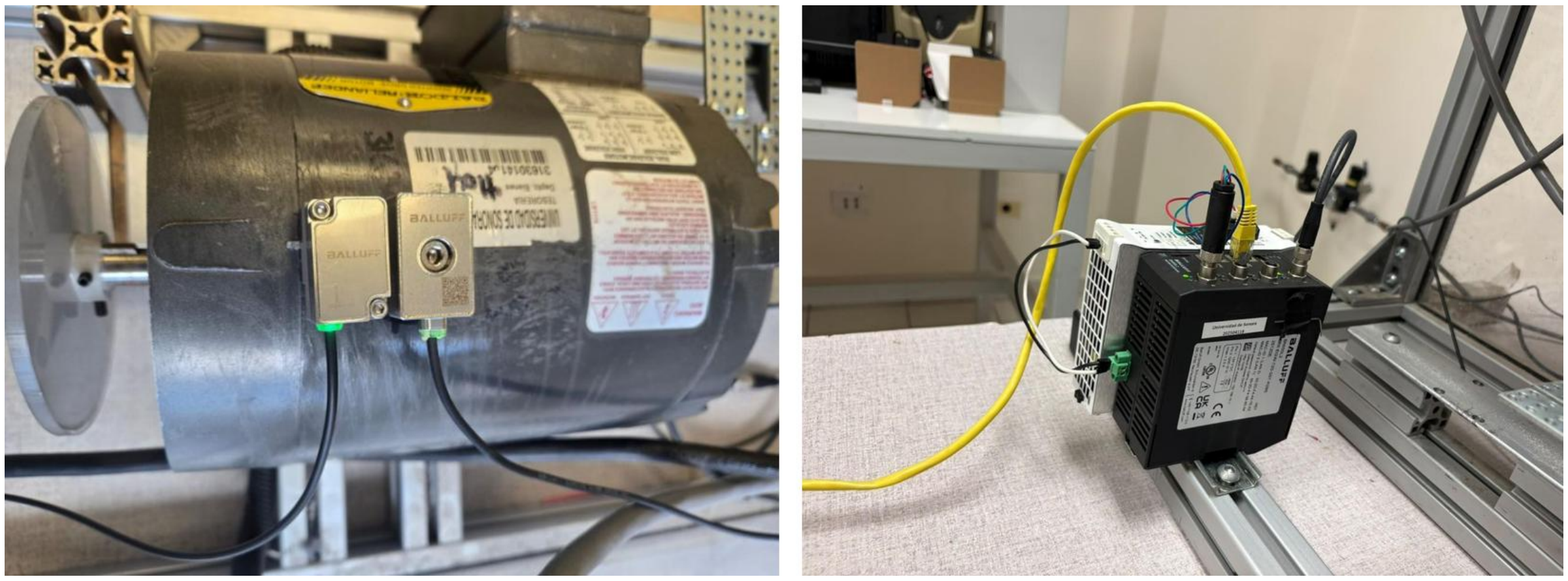

**Figure 2:** Experimental testbed at the University of Sonora: (left) Baldor-Reliance IDNM3538 three-phase induction motor instrumented with dual Balluff BCM0001/BCM0003 IO-Link sensors on the housing; (right) Balluff CMTK IO-Link edge gateway connected over Ethernet.

## 3.2 Offline Stage: Acquisition, Chronological Split, and 1D-CNN Training

Prior to recording the primary 15-speed benchmark dataset, the motor was operated at 45 Hz for 15 minutes as a warm-up procedure (motor housing temperature was not instrumented). A Python acquisition script running on a laptop connected to the CMTK over Ethernet polled both IO-Link ports via REST at 1 Hz, verified synchronized valid frames (and mirrored register integrity on the R16E), and logged 300 steady-state readings (5 minutes) per speed from V1 to V15 after waiting for each speed transition to settle. This produced a balanced 4,500-row reference dataset with zero missing values. Six channels were retained as model inputs (X, Y, and Z RMS acceleration from both sensors); vector resultants were excluded from the primary model because they are deterministic functions of the three orthogonal axes.

To prevent leakage into the final test score, each 300-second speed block was partitioned chronologically before windowing: the first 240 s (80%) formed the training set and the final 60 s (20%) were reserved exclusively for held-out testing. Within each partition and speed class, consecutive readings were grouped into overlapping sliding windows of length $L = 4$ samples ($4 \times 6$ tensors) with stride $S = 1$, ensuring no window crossed speed boundaries or the train/test boundary. This yielded 3,555 training windows (237 per speed) and 855 test windows (57 per speed).

A compact supervised 1D-CNN was trained to classify the 15 operating speeds from the $4 \times 6$ temporal tensors. Table 2 summarizes the primary edge model (12,591 trainable parameters, ~49.2 KB in 32-bit floating point) alongside the compact variants used in the live MQTT validation protocols. The primary 15-speed model stacks two valid Conv1D layers (32 and 64 filters, kernel size $K = 2$, ReLU activation) each followed by 0.3 dropout [31], a Global Average Pooling (GAP) layer [32], a 100-unit dense layer, and a 15-class Softmax output. With input length $L = 4$ and two valid $K = 2$ convolutions, 2 time steps remain before GAP collapses the temporal axis into a 64-element channel-wise mean vector, reducing parameter count and overfitting risk compared to flattening. Training used the Adam optimizer [33] and categorical cross-entropy loss for 100 epochs (batch size 8), selecting the best epoch via a 20% validation split of the training windows and assessing training stability via stratified 5-fold cross-validation on the training windows before a single final evaluation on the chronologically held-out test set. Because both the 5-fold CV and the 20% internal validation split partition stride-1 overlapping training windows (where neighboring windows share 3 of 4 samples), they reflect within-session stability rather than leak-free generalization, as discussed in Section 5.

**Table 2:** Summary of 1D-CNN model configurations across the primary 15-speed edge pipeline and live MQTT validation experiments.

| Experimental Phase | Classes & Sensors | Input Tensor (L×D) | Conv1D / Dense Topology & Params | Optimizer & Regularization | Chronological Split |
| --- | --- | --- | --- | --- | --- |
| Primary 15-Speed Offline & RPi 5 Replay | 15 speeds (V1–V15), 2 sensors (6 axes) | 4 × 6 (S = 1) | Conv1D(32, K=2) → Conv1D(64, K=2) → GAP → Dense(100) → Softmax(15) (12,591 params, 49.2 KB) | Adam, batch 8, Dropout 0.3, 100 epochs (5-fold CV on train) | 80% / 20% (240 s / 60 s) |
| Same-Day Live MQTT (8-Speed Two-Band) | 8 speeds (V1–V4, V12–V15), Port 1 (3 axes) | 10 × 3 (S = 1) | Conv1D(64, K=3, ELU) → Conv1D(32, K=3, ELU) → GAP → Dense(128) → Softmax(8) (12,072 params, 47.2 KB) | 24-run grid: Nadam, LR 0.01, batch 16, Dropout 0.0, StandardScaler | 70% / 15% / 15% (600 s/class) |
| Same-Day Live MQTT (3 Close Speeds) | 3 close speeds (V1–V3), Port 1 (4 ch, incl. res.) | 10 × 4 (S = 1) | Conv1D(64, K=3, ELU) → Conv1D(32, K=3, ELU) → GAP → Dense(128) → Softmax(3) (11,619 params, 45.4 KB) | 24-run grid: Nadam, LR 0.01, batch 16, Dropout 0.0, StandardScaler | 70% / 15% / 15% (100 s/class) |
| Cross-Day Live MQTT (16 States) | 16 states (V0–V15), 2 sensors (6 axes) | 10 × 6 (S = 1) | Conv1D(24, K=3, ELU) → Conv1D(16, K=3, ELU) → GAP → Dense(32) → Softmax(16) (2,696 params, 10.5 KB) | 24-run grid: RMSprop, LR 0.001, batch 32, Dropout 0.2, z-score | 60% / 20% / 20% (600 s/class) |

Diagnostic performance was quantified per speed class i from the confusion matrix counts—true positives, false positives, and false negatives—using precision, recall, and F1-score [29]:

$$P_i = \frac{TP_i}{TP_i + FP_i}, \quad R_i = \frac{TP_i}{TP_i + FN_i} \tag{4}$$

$$\mathrm{F1}_i = \frac{2P_iR_i}{P_i + R_i} \tag{5}$$

Global performance was summarized via overall classification accuracy and either weighted F1-score or true macro F1-score (the unweighted mean of per-class F1 scores across all classes).

### 3.3 Online Edge Stage on Raspberry Pi 5 and Persistence Alerting

To benchmark edge execution, the trained primary 15-speed 1D-CNN (12,591 parameters, $L = 4$) was deployed on a Raspberry Pi 5 (Arm Cortex-A76 at 2.4 GHz) accessible remotely via VPN. The 900 chronologically held-out test readings (60 s per speed, V1 to V15) were streamed continuously at 1 Hz into a 4-sample ring buffer. Because the buffer advances one sample per second, windows immediately following a speed step mix readings from two consecutive speeds. Per-window inference latency was timed individually on the Raspberry Pi 5. To prevent isolated single-window misclassifications from causing nuisance stops, a setpoint-disagreement alert was raised when the predicted class differed from the VFD console speed for 3 consecutive seconds (counted once on the third second). Note that this 3 s persistence threshold is tied to the 4-sample buffer length: a speed change can legitimately produce up to 3 consecutive mixed-window mismatches, and the rule does not transfer directly to the 10-sample live MQTT models (whose buffer refill takes ~10 s after a reset). Online behavior was measured via reaction delay after speed transitions and steady-state false alert count [30].

### 3.4 Live MQTT Streaming Validation Protocols

Because replayed test streams come from the tail of the same recording session as the training data, three live MQTT experiments were executed on a host laptop connected directly to the running motor and CMTK broker (port 1883, 1 Hz) to evaluate robustness under progressively stricter conditions (Table 2):

1. Same-Day 8-Speed Two-Band Live MQTT Test: To evaluate live single-sensor separability across two disjoint speed bands—low speeds (V1–V4, 5–14 Hz) and high speeds (V12–V15, 40–50 Hz), omitting mid-range speeds V5–V11—600 samples per class were collected over MQTT from the three orthogonal Port 1 acceleration axes ($D = 3$;

4,800 rows). After a 70/15/15 chronological split, training-only StandardScaler normalization, and $L = 10$ windowing (3,288 train, 648 val, 648 test windows), a 24-run grid search selected the optimal 12,072-parameter (47.2 KB) 1D-CNN, which was then evaluated live over MQTT for 100 consecutive predictions per speed (800 total predictions).

2. Same-Day 3-Close-Speed Live MQTT Test: To test sensitivity to tightly spaced low-amplitude regimes, an offline recording of 100 readings per speed (300 total) was collected from Port 1 at three adjacent low speeds (V1, V2, V3, separated by $<0.0003$ g in mean resultant). Unlike the primary and 8-speed models, this experiment retained all four channels published on Port 1 (X, Y, Z, and the vector resultant, $D = 4$). With $L = 10$ and a 70/15/15 chronological split, this yielded 183 training, 18 validation, and only 18 held-out test windows (6 per class). A grid-tuned 11,619-parameter 1D-CNN was then evaluated in a separate live MQTT run 20–35 minutes later, collecting 375 live predictions (113 at V1, 122 at V2, and 140 at V3).

3. Cross-Day 16-State Random-Order Live MQTT Stress Test: A complete 16-state dataset covering V0 (Motor off) plus all 15 running speeds V1–V15 (600 samples/class = 9,600 samples) was logged from both sensors (6 axes) in one session, split 60/20/20 chronologically, z-score scaled on training statistics, and segmented into $L = 10$ windows (351 train, 111 val, 111 test windows/class). A lightweight 2,696-parameter 1D-CNN (selected via 24-run grid search: RMSprop, LR = 0.001, batch 32, dropout 0.2) was then tested live on a separate day across all 16 states visited in random order across 16 contiguous segments (1 initial state plus 15 speed transitions), producing 1,293 labeled predictions: 960 steady-state predictions (60 per state) plus 333 predictions falling inside a fixed post-change evaluation mask (~21 predictions per segment following a 10-sample buffer reset on each speed change).

# 4. Experimental Results

## 4.1 15-Speed Offline Characterization and Cross-Validation

Figure 3 illustrates the mean and standard deviation of RMS acceleration across all 15 drive frequencies (V1–V15, 5–50 Hz) for both IO-Link sensors in the primary dataset. On the R16E (port 2), the Y and Z axes increased smoothly with frequency while the X axis remained below 0.007 g. On the R15E (port 1), the X axis exhibited a pronounced structural resonance peak of 0.068 g at 33 Hz (V10), declining to 0.041 g at 36 Hz (V11), rising slightly to 0.051 g at 40 Hz (V12), and falling to 0.039 g at 45 Hz (V13) and 0.027 g at 50 Hz (V15). At the two highest speeds—49 Hz (V14) and 50 Hz (V15), separated by only 1 Hz (shaft frequencies ~24.5 and ~25.0 Hz)—the mean RMS acceleration across all six axes nearly overlapped, and R15E Y-axis variance reached its dataset maximum (SD = 0.0089 g).

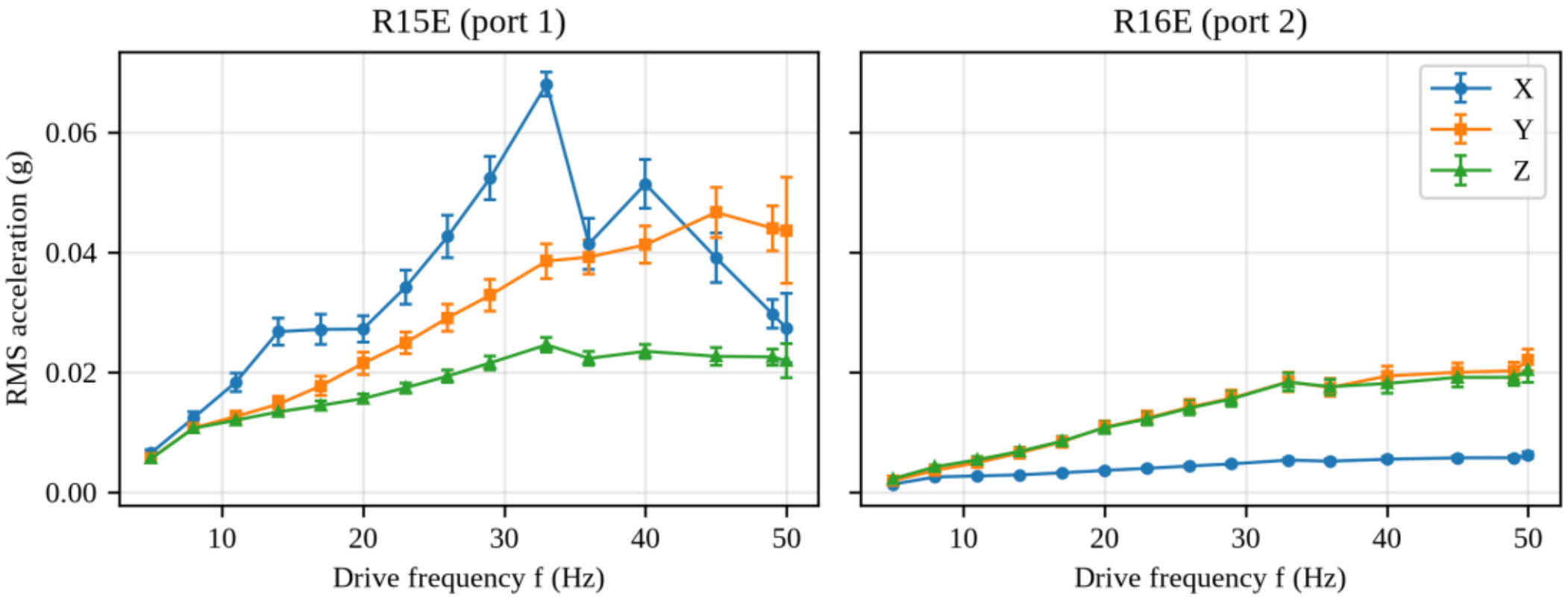

**Figure 3:** Mean RMS acceleration and ±1 SD error bars per axis across all 15 VFD drive frequencies (V1–V15, 5–50 Hz, 300 readings per speed) for Balluff BCM R15E (port 1) and BCM R16E (port 2).

**Table 3:** Stratified 5-fold cross-validation results of the 15-speed 1D-CNN on the 3,555 training windows (Mean ± population SD, ddof = 0).

| Metric | Fold 1 | Fold 2 | Fold 3 | Fold 4 | Fold 5 | Mean ± Pop. SD |
|---|---|---|---|---|---|---|
| Accuracy (%) | 95.4 | 95.1 | 94.4 | 94.8 | 96.9 | 95.3 ± 0.9 |
| Weighted F1 | 0.953 | 0.946 | 0.940 | 0.947 | 0.969 | 0.951 ± 0.010 |

Evaluated once on the 855 chronologically held-out test windows (57 windows per speed), the network achieved 95.3% overall accuracy and a weighted F1-score of 0.951 (compared to a 6.7% random-chance baseline). As detailed in Table 4 and Figure 4, 10 of the 15 speeds achieved 1.00 recall, and 6 speeds achieved perfect 1.00 F1-scores (V1, V6, V9, V10, V11, and V12). Most errors concentrated at the top two frequencies: 21 of 57 windows from V15 (50 Hz) were misclassified as V14 (49 Hz) and 4 as V13 (45 Hz), reducing V15 recall to 0.56 and V14 precision to 0.72, directly reflecting the 49/50 Hz physical RMS overlap in Figure 3. The only other notable confusion occurred at V5 (17 Hz), where 8 of 57 windows were assigned to V4 (14 Hz), even though Figure 3 shows distinct mean RMS levels at 14 and 17 Hz.

**Table 4:** Per-class precision, recall, and F1-score on the 15-speed chronologically held-out test set (57 windows/speed).

| Metric | V1 | V2 | V3 | V4 | V5 | V6 | V7 | V8 | V9 | V10 | V11 | V12 | V13 | V14 | V15 |
|---|---|---|---|---|---|---|---|---|---|---|---|---|---|---|---|
| Precision | 1.00 | 0.98 | 1.00 | 0.88 | 1.00 | 1.00 | 1.00 | 0.97 | 1.00 | 1.00 | 1.00 | 1.00 | 0.93 | 0.72 | 0.89 |
| Recall | 1.00 | 1.00 | 0.98 | 1.00 | 0.86 | 1.00 | 0.96 | 1.00 | 1.00 | 1.00 | 1.00 | 1.00 | 1.00 | 0.93 | 0.56 |
| F1-score | 1.00 | 0.99 | 0.99 | 0.93 | 0.92 | 1.00 | 0.98 | 0.98 | 1.00 | 1.00 | 1.00 | 1.00 | 0.97 | 0.81 | 0.69 |

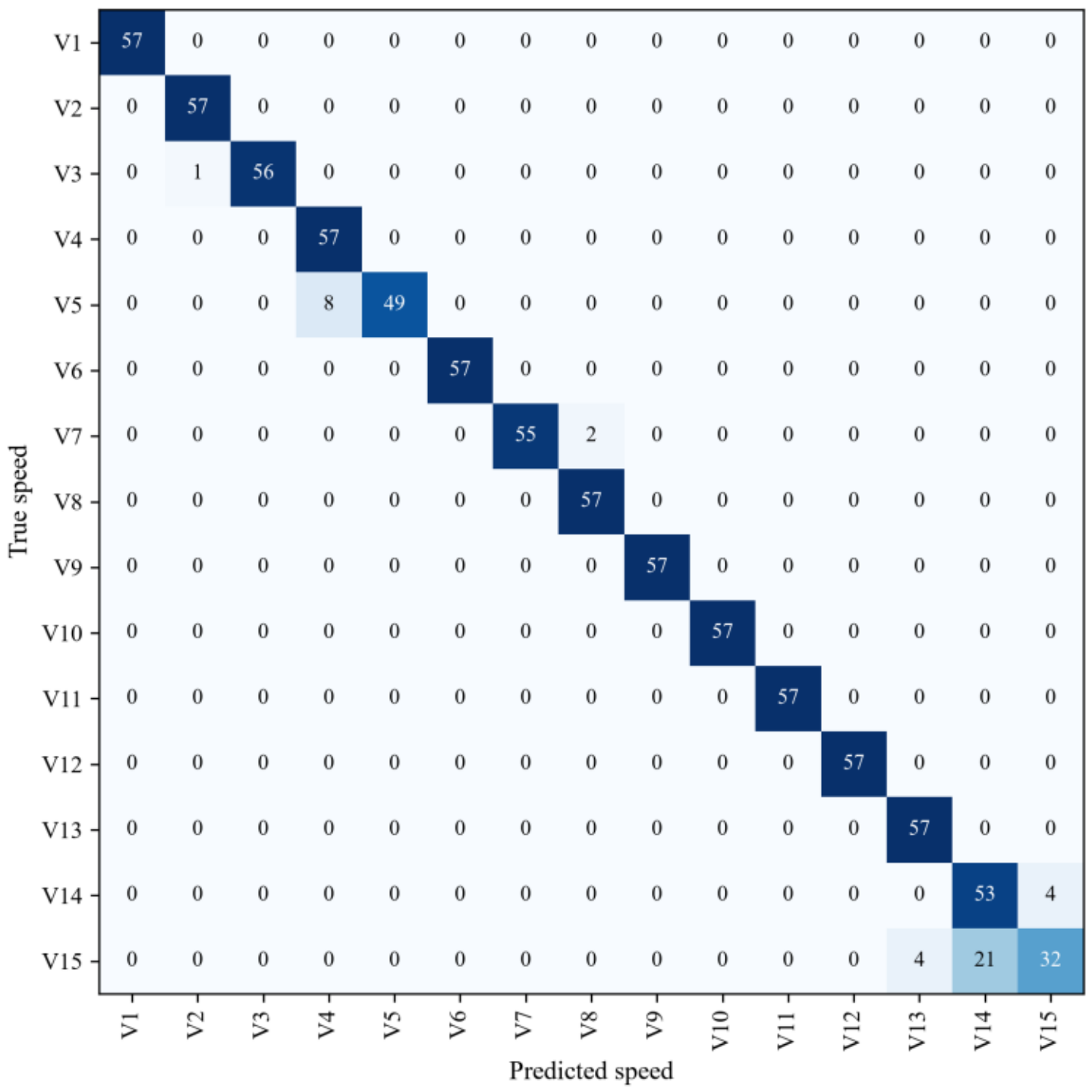

**Figure 4:** Confusion matrix of the 15-speed 1D-CNN on the 855 chronologically held-out test windows across V1–V15 (95.3% accuracy, 0.951 weighted F1).

## 4.2 Online Edge Replay and Alerting on Raspberry Pi 5

Streaming the 900 held-out test readings at 1 Hz through the 4-sample ring buffer on the Raspberry Pi 5 produced 897 real-time classifications. Single-window inference on this 12,591-parameter model took 6.61 ms on average, with a 99th percentile of 9.48 ms and a maximum of 11.73 ms—consuming less than 1.2% of the 1,000 ms sensor sampling period. Including mixed-speed transition windows, the edge model matched the console setpoint during 92.75% of all seconds. Across the 14 speed transitions, the network locked onto the new speed in 1.79 s on average and 3.0 s at most.

Applying the 3-second persistence rule generated 8 total alerts across the 15-minute run. Three occurred 2 s after a speed step (at V4, V11, and V15) while the 4-sample ring buffer still contained samples from the preceding speed. Five false alerts occurred during steady-state operation: one at V5 (classified as V4), one at V14 (classified as V15), and three at V15 (two classified as V14 and one as V13). Thus, three of the five steady-state false alerts were direct V14/V15 (49/50 Hz) confusions and a fourth was V15 misclassified as V13 (45 Hz), while every isolated single-window error across the remaining speeds was filtered out before reaching the operator.

## 4.3 Live MQTT Streaming: Same-Day vs. Cross-Day Robustness

Table 5 consolidates performance across all offline, edge-replay, same-day live MQTT, and cross-day live MQTT evaluations. All F1 scores are reported consistently using either weighted F1 (w) or true macro F1 (m, the unweighted mean of per-class F1 scores).

**Table 5:** Consolidated 1D-CNN performance across offline, edge-replay, same-day live MQTT, and cross-day live MQTT evaluations.

| Evaluation Mode | Classes | Test Volume | Accuracy | F1-Score | Key Operational Observation |
| --- | --- | --- | --- | --- | --- |
| 15-Speed Offline (Held-Out) | 15 (V1–V15) | 855 windows | 95.30% | 0.951 (w) | 6/15 classes at 1.00 F1; overlap at V14/V15 |
| 15-Speed Edge Replay (RPi 5) | 15 (V1–V15) | 897 preds | 92.75% | — | 6.61 ms avg latency; 5 steady-state false alerts (3 s rule) |
| 8-Speed Two-Band Offline | 8 (V1–V4, V12–V15) | 648 windows | 99.69% | 0.997 (w) | 1.00 F1 on 6 classes; 79/81 on V14; replay matches 99.69% |
| 8-Speed Two-Band Same-Day Live | 8 (V1–V4, V12–V15) | 800 preds | 91.25% | 0.910 (m) | 100% on V1, V4, V12, V14; errors within band (22 V15→V13) |
| 3-Close-Speed Offline (Held-Out) | 3 (V1–V3) | 18 windows | 100.0% | 1.000 (m) | Tiny held-out set (6 windows/class) from 100 s/class run |
| 3-Close-Speed Same-Day Live | 3 (V1–V3) | 375 preds | 80.80% | 0.800 (m) | Separate live run 20–35 min later; all errors +1 speed up |
| 16-State Offline (Held-Out) | 16 (V0–V15) | 1,776 windows | 90.30% | 0.904 (m) | 1,604/1,776 correct; confusion at V11, V14, V15 |
| 16-State Cross-Day Live (Steady) | 16 (V0–V15) | 960 steady (1,293 tot.) | 53.00% (52.7% all) | 0.475 (m) | Upward shift on V4–V8; V9–V15 collapse onto V13 |

Note: (w) denotes weighted F1-score; (m) denotes true macro F1-score (unweighted mean of per-class F1). For the balanced 960-prediction cross-day steady-state matrix (Figure 6a), macro recall equals accuracy (0.530), macro precision is 0.468 (zero-division = 0), and true macro F1 is 0.475.

Same-Day Live MQTT Performance: In the two-band 8-speed live MQTT campaign (V1–V4 and V12–V15; mid-range V5–V11 omitted), the fine-tuned 12,072-parameter model achieved 99.69% offline accuracy (and identical 99.69% sample-by-sample replay accuracy) and maintained 91.25% overall accuracy (730/800, macro F1 = 0.910) when streaming live over MQTT (Figure 5). Four speeds (V1, V4, V12, V14) achieved 100% live accuracy, while V13 (88%), V3 (87%), V2 (81%), and V15 (74%) exhibited errors that remained within each speed band (zero cross-band errors). However, errors were not strictly adjacent: 22 of the 26 V15 (50 Hz) errors were classified as V13 (45 Hz), skipping V14 (49 Hz). In the 3-close-speed test (V1–V3 separated by $<0.0003$ g), the model scored 100% on its tiny 18-window offline test set (6 windows/class), then dropped to 80.8% (303/375, macro F1 = 0.800) during a separate 375-prediction live run 20–35 minutes later, with every error shifting one class upward (V1 → V2 and V2 → V3).

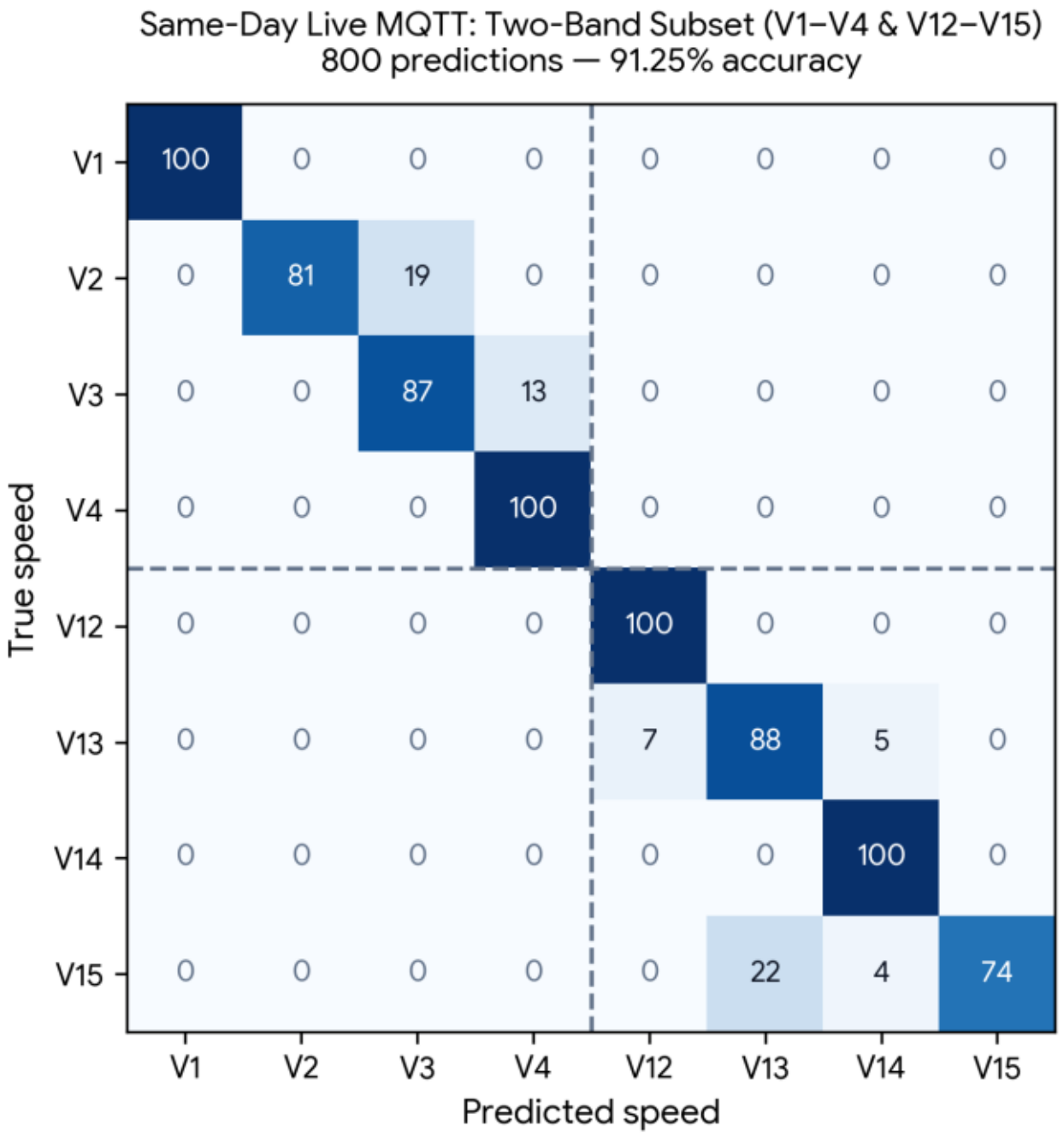

**Figure 5:** Same-day live MQTT confusion matrix for the two-band 8-speed subset—low-speed band (V1–V4) and high-speed band (V12–V15), separated by dashed lines; mid-range speeds V5–V11 were omitted (100 predictions/speed, 800 total, 91.25% accuracy). Note that 22 of 26 V15 errors map to V13, skipping V14.

When the complete 16-state model (V0–V15; 90.3% offline accuracy, macro F1 = 0.904) was evaluated live on a separate day across all 16 states visited in random order (16 segments, 15 transitions), steady-state accuracy dropped to 53.0% (509/960; macro recall = 0.530, true macro F1 = 0.475), and overall accuracy including all 1,293 predictions was virtually identical at 52.7% (681/1,293), as shown in Figures 6a and 6b. The failure spanned two distinct regimes rather than affecting only high speeds: (i) across mid-range speeds V4–V8 (14–26 Hz), predictions shifted upward by roughly one to two classes (V4 → V5 in 12/60, V5 → V6 in 28/60, V6 → V8 in 26/60, V7 → V8 in 60/60 at 0% accuracy, and V8 → V9 in 14/60); and (ii) across upper-range speeds V9–V15 (29–50 Hz), predictions collapsed almost entirely onto V13 (V9, V11, V14, and V15 all at 0% accuracy and 60/60 predicted as V13; V10 split 20/60 as V12 and 40/60 as V13), reducing V13 steady-state precision to 59/349 = 0.169. Only V0 (Motor off) and V1–V3 remained at 100% steady-state accuracy (60/60 each).

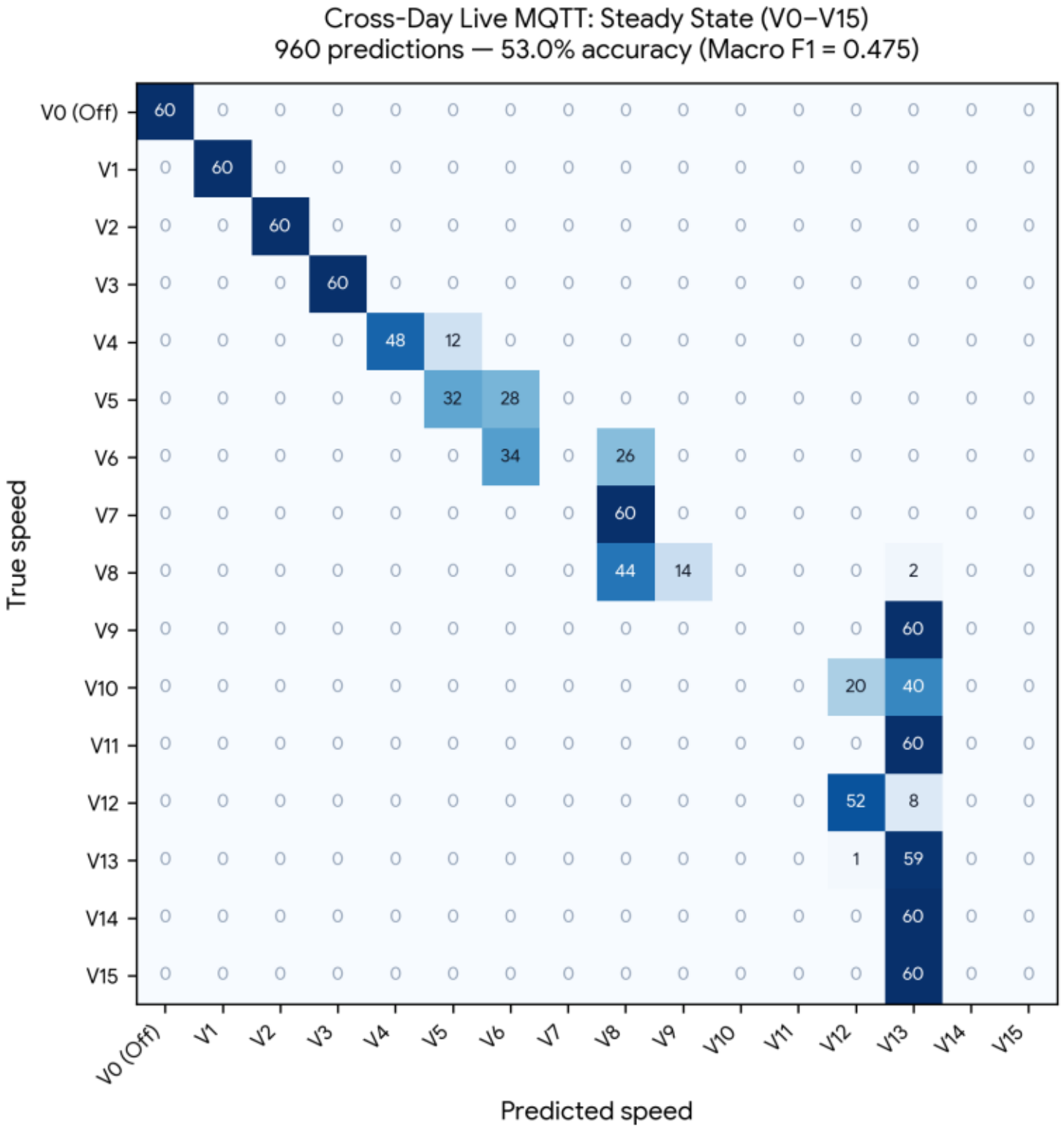

**Figure 6a:** Cross-day live MQTT steady-state confusion matrix across all 16 operating states V0 (Motor off) through V15 (60 steady-state predictions per class, 960 total, 53.0% accuracy, true macro F1 = 0.475), showing both mid-range upward shifts (V4–V8) and upper-range collapse onto V13 (V9–V15).

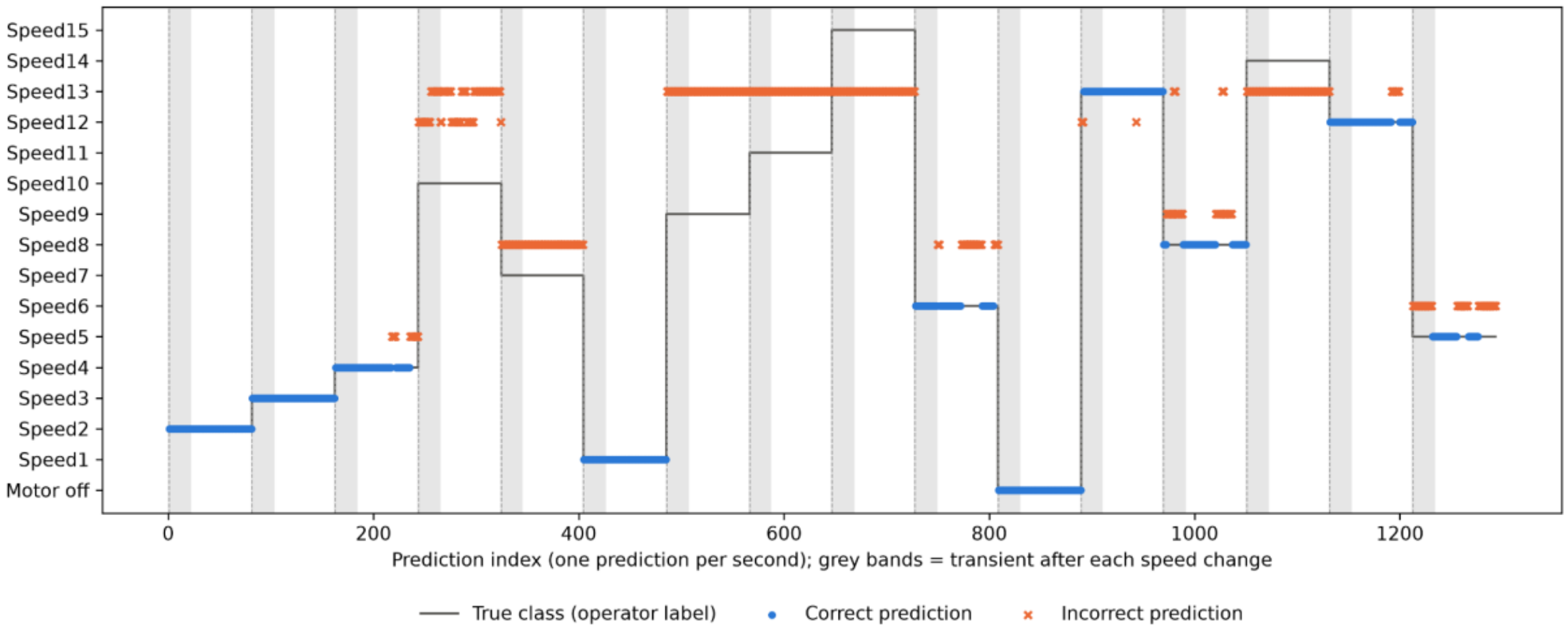

**Figure 6b:** Cross-day live MQTT prediction sequence (1,293 predictions at 1 Hz) across 16 randomized segments (15 speed transitions; Motor off = V0, Speed1–Speed15 = V1–V15). Grey bands denote a fixed ~21-prediction post-change evaluation mask (333 masked predictions total); blue circles and orange crosses indicate correct and incorrect predictions.

Comparing the training and test-day sensor distributions showed that X-axis RMS acceleration increased by more than 30% on both sensors on the test day, while Y- and Z-axis RMS values shifted by less than 9%. Because the primary 15-speed baseline peaks in X-axis RMS at V10 (0.068 g, Figure 3) and the 16-state training baseline peaks at V12 (0.053 g, with V13 lower at 0.039 g), the collapse of V9–V15 onto V13 and the upward class drift across V4–V8 cannot be explained by a simple univariate X-axis maximum; instead, they reflect how the combined multivariate shift across all six standardized channels interacted with the learned 1D-CNN decision boundaries. Furthermore, because excluding the fixed ~21-prediction post-change grey mask (333 masked predictions total, ~30 s after each switch including the 10-sample buffer refill) changed accuracy by only 0.3 percentage points (52.7% overall vs. 53.0% steady state), post-change transients did not drive the accuracy drop. Although resetting the 10-sample buffer prevented prior-speed contamination (only 2 of 161 masked errors matched the previous class) and 8 of the 10 classes that produced any correct predictions matched on the first post-buffer prediction, V5 did not produce its first correct prediction until the 20th sample and remained heavily error-prone even in steady state (28/60 misclassified as V6).

## 5. Discussion and Limitations

Speed Classification vs. True Condition Monitoring: A central conceptual distinction must be stated plainly. Although Section 2.1 motivates healthy-baseline anomaly detection, the 1D-CNNs implemented here are supervised closed-set speed classifiers, not fault detectors. Every incoming vibration window is forced into one of the trained speed classes, and 'alerts' are defined strictly as persistent disagreement with the VFD console setpoint. No mechanical or electrical faults were induced, and no direct link between setpoint-disagreement alerts and physical fault severity has yet been proven. An unseen mechanical fault could either trigger a setpoint disagreement (if it shifts vibration into another speed's region) or be silently absorbed into the current speed class. Establishing true condition monitoring requires pairing regime tracking with out-of-distribution scoring and validating against seeded faults.

Edge Compute vs. Cross-Day Generalization: Computational cost is not the limiting factor. Across the four architectures (2,696 to 12,591 parameters, ≤49.2 KB in float32), offline held-out accuracies span 90.3%–99.7%. On the Raspberry Pi 5, the primary 12,591-parameter, 4-sample model executed in 6.61 ms on average—well under the 1,000 ms reporting period (note that the 10-sample live MQTT models were executed on a host laptop and were not benchmarked on the Raspberry Pi 5). Conversely, the cross-day stress test demonstrates that single-session chronological tail splits—and especially stride-1 overlapping 5-fold CV and random 20% validation splits, where adjacent windows share 3 of 4 samples across folds—provide an overly optimistic estimate of field robustness. Likewise, the 91.25% same-day live score on the two-band 8-speed subset omits the mid-range band (V5–V11), where V5 showed offline confusion with V4 and V5–V11 suffered severe cross-day drift, so it is not directly comparable to full-range 15/16-state accuracy. Similarly, the 100% offline score of the 3-close-speed model rests on only 18 test windows (6 per class).

Physical Drift Hypotheses and Unmeasured Confounders: The physical cause of the >30% cross-day X-axis RMS shift remains an open hypothesis rather than a measured result. Mounting flat-bottomed BCM housings directly onto the curved cylindrical motor shell may create an unstable contact interface sensitive to micro-shifts; however, because both independently mounted sensors exhibited a >30% X-axis increase on the same test day, a shared external cause—such as a slight shift in the motor's base-frame mounting bolts, VFD/supply variation, or unmeasured ambient/thermal changes (motor temperature was not logged)—must also be considered. Controlled remounting and temperature-logged repeat trials are needed to isolate the true source.

Feature Resolution and Alerting Constraints: Broadband RMS acceleration alone exhibits reduced separability where adjacent setpoints sit very close together—specifically the single 1 Hz step between V14 (49 Hz) and V15 (50 Hz), whereas all other Table 1 steps span 3–5 Hz—or where amplitude plateaus above structural resonances. Adding ISO 20816-1 RMS vibration velocity, peak acceleration, or spectral features may resolve these overlaps. Finally, the 3 s persistence rule is coupled to the 4-sample buffer (still permitting 3 transition alerts during instantaneous replay steps) and does not apply directly to 10-sample windows, while real VFD ramps and mechanical load variations remain to be evaluated.

## 6. Conclusions and Future Work

This paper documented and stress-tested an end-to-end operating-regime monitoring pipeline for a VFD-driven three-phase induction motor using commercial IO-Link vibration sensors (Balluff BCM R15E/R16E), a Balluff CMTK gateway, and compact supervised 1D-CNNs. On chronologically held-out same-session test segments across 15 speeds (V1–V15, 5–50 Hz), the primary 12,591-parameter, 4-sample 1D-CNN achieved 95.3% accuracy (weighted F1 = 0.951), with 6 speeds reaching 1.00 F1. Replayed at 1 Hz on a Raspberry Pi 5 edge computer, inference averaged 6.61 ms (11.73 ms max), and a 3-second setpoint-disagreement persistence rule filtered out isolated errors, leaving 5 steady-state false alerts—three of which were direct V14/V15 (49/50 Hz) confusions.

Live MQTT streaming on a host laptop exposed the gap between same-session benchmarks and multi-day deployment. Same-day live testing achieved 91.25% accuracy on a two-band 8-speed subset (with errors staying within each band, though V15 skipped V14 to map onto V13 in 22/100 predictions) and 80.8% across 3 closely spaced low speeds. Across days, however, 16-state random-order live validation dropped from 90.3% offline to 53.0% steady-state online (52.7% including masked post-change intervals; true macro F1 = 0.475), driven by cross-day steady-state distribution shift (including a >30% X-axis RMS increase on both sensors) that caused upward class drift across V4–V8 and collapse onto V13 across V9–V15. These results confirm that 1 Hz IO-Link telemetry is computationally viable for real-time edge deep learning, while demonstrating that single-session evaluations cannot guarantee cross-day stability.

Future work will focus on four concrete steps: (1) installing rigid flat mounting pads, logging motor and ambient temperatures, and collecting multi-day, multi-load datasets across ascending, descending, and randomized speed profiles to isolate and mitigate cross-day sensor drift; (2) evaluating seeded physical faults (rotor unbalance, shaft misalignment, bearing defects) alongside ISO-aligned vibration velocity indicators and out-of-distribution anomaly scoring to bridge speed classification to true fault diagnosis; (3) decoupling alert suppression from buffer length during real VFD acceleration ramps; and (4) benchmarking live MQTT inference directly on the Raspberry Pi 5 and microcontroller-class edge hardware.

## Acknowledgment

This work was partially supported by the Secretaría de Ciencia, Humanidades, Tecnología e Innovación (SECIHTI) and the University of Sonora (UNISON), Hermosillo, Mexico.